\documentclass[sigconf,nonacm]{acmart}
\AtBeginDocument{%
  }

\usepackage{listings,array}
\usepackage{needspace,flushend}\makeatletter\@ACM@balancefalse\makeatother
\setcopyright{none}
\renewcommand\footnotetextcopyrightpermission[1]{}
\begin{document}
\raggedbottom

\title{Extending Kernel Fusion of Dynamic Shapes in PyTorch}

\author{Joshveer Grewal}
\email{jvgrewal@umich.edu}
\affiliation{%
  \institution{University of Michigan}
  \city{Ann Arbor}
  \state{Michigan}
  \country{USA}
}

\author{Cyrus Desai}
\email{cyrusd@umich.edu}
\affiliation{%
  \institution{University of Michigan}
  \city{Ann Arbor}
  \state{Michigan}
  \country{USA}
}

\author{Eric Ni}
\email{nier@umich.edu}
\affiliation{%
  \institution{University of Michigan}
  \city{Ann Arbor}
  \state{Michigan}
  \country{USA}
}

\author{Sam Desai}
\email{desaisam@umich.edu}
\affiliation{%
  \institution{University of Michigan}
  \city{Ann Arbor}
  \state{Michigan}
  \country{USA}
}

\begin{abstract}
Machine learning workloads frequently encounter variable sequence lengths, batch sizes, and image resolutions. While PyTorch's \texttt{torch.compile} supports these dynamic shapes through symbolic dimensions, TorchInductor often generates more kernels than it does for equivalent static shapes, increasing memory traffic and kernel launch overhead. We traced these missed fusions and organized our fixes into a four-category taxonomy: equalities the compiler had already recorded but did not use, equalities that hold only for some inputs, operations that a shape fact proves trivial, and supporting infrastructure. For the first category, every fusion decision now goes through one check that consults the recorded shape facts. For the second, the scheduler guards the most profitable blocked fusion and keeps the unfused graph as a fallback. All 26 shape-proven rewrites reduced the number of Metal launches on an Apple M5, with speedups of up to $9.17\times$, and 23 of them also shortened compilation. On NVIDIA A40 and RTX PRO 6000 Blackwell GPUs, splitting a normalized tensor into attention heads ran $1.17$--$1.30\times$ faster for a medium-sized input tensor, and up to $2.32\times$ faster for a large input tensor size on Blackwell.
\end{abstract}
\renewcommand{\shortauthors}{Grewal et al.}

\maketitle

\section{Introduction}

\texttt{torch.compile} speeds up PyTorch programs fusing operations into fewer generated kernels, which saves memory traffic and launch overhead. This works best when tensor shapes are static. Real workloads often have shapes that vary between calls, such as batch size, sequence length, or image resolution. In practice, the dynamic-shape version of a program often compiles to \emph{more} kernels than the static version of the same program. These extra kernels are missed fusion opportunities, and they directly cost performance.

Prior work on dynamic-shape compilers, notably BladeDISC~\cite{zheng2024bladedisc}, tracks shape relationships for fusion decisions. TorchInductor already tracks many such facts, but each component of the compiler handles shapes differently. This means there are many inconsistencies and missed fusion opportunites in Inductor.

This paper makes two contributions:
\begin{enumerate}
  \item \textbf{Fixes in TorchInductor.} We make fusion decisions using known
        shape facts consistently, and add a scheduler step that speculates on unknown symbol equalities with a Dynamo guard while keeping the unfused graph as a correct fallback. We also extend horizontal matmul batching to symbolic shapes. These fixes improved execution time up to $1.4\times$ on an A40 GPU.
  \item \textbf{A taxonomy of missed fusion.} We classify every fix into four
        categories, described in Table~\ref{tab:taxonomy} below.
\end{enumerate}

Our implementation is publicly available in our \href{https://github.com/Joshveer/pytorch/tree/b5a0aeebc6284e63579752d702f4938a17b15e3e}{PyTorch fork}, with individual optimization revisions linked in the appendix.

\section{Background}

\subsection{Kernel fusion}
If one kernel computes a row sum and a second applies an activation, the first writes the sum to device memory and the second reads it back. A fused kernel can apply the activation while the sum is still in a register, saving a launch and a round trip to memory.

\subsection{Fusion in TorchInductor}
TorchInductor, the default backend of \texttt{torch.compile}~\cite{ansel2024pytorch2}, lowers a graph of PyTorch operations into computations that its scheduler can combine. To fuse a producer and a consumer, the scheduler must map their iterations to a common schedule and preserve the order of dependent reads and writes. It also estimates the benefit of fusion, including how much memory traffic the combined kernel would save. An external library call can prevent the scheduler from combining otherwise compatible operations.

\subsection{How dynamic shapes affect fusion}
\label{sec:dynamic-shapes}
TorchInductor represents dynamic dimensions as symbolic integers. During tracing, \texttt{ShapeEnv} records bounds and relationships among these symbols. Dynamo checks guards at runtime to determine whether it can reuse a compiled graph.

\paragraph{Splitting a dimension}
The following code divides $C$ channels among $H$ attention heads after softmax.
\begin{lstlisting}
y = x.softmax(-1)  # x has shape (B, T, C)
z = y.view(B, T, H, C // H) * 2
\end{lstlisting}
The scheduler sees $C$ elements per row before the reshape and $H\lfloor C/H\rfloor$ afterward. The two expressions are equal when $H$ divides $C$. The original comparison missed this equality even though tracing had recorded the divisibility constraint. For $H=8$, using that fact reduced the dynamic Metal forward pass from two generated kernels to one.

\Needspace{8\baselineskip}
\paragraph{Equal widths, distinct symbols}
In the next example, the reduction produces one scalar per row. Broadcasting makes the multiplication valid even when the widths differ.
\begin{lstlisting}
# x: [M, D1]    y: [M, D2]
r = x.pow(2).mean(-1, keepdim=True)
out = y * torch.rsqrt(r + 1e-6)
\end{lstlisting}
When $D_1=D_2$, the reduction and multiplication can share a schedule. In our Metal tests, the guarded graph used one forward kernel for equal widths and two for unequal widths. A stream containing both cases compiled two graphs on demand. Dynamo reused the appropriate graph on subsequent calls.

\section{Related Work}

\paragraph{BladeDISC}
BladeDISC~\cite{zheng2024bladedisc} propagates relationships among symbolic dimensions, including equalities between products, to decide which operations can fuse. It also generates multiple kernel versions and selects among them at runtime. Our scheduler uses TorchInductor's existing shape analysis and relies on Dynamo's guard cache to select a compiled graph.

\paragraph{Other dynamic-shape compilers}
Nimble~\cite{shen2021nimble} compiles neural networks with dynamic shapes and control flow. Relax~\cite{lai2023relax} tracks symbolic shapes across graph and tensor operations. DietCode~\cite{zheng2022dietcode} tunes kernels for a range of input sizes. Our work addresses a scheduling decision within TorchInductor, namely whether two computations can share a kernel.

\section{Methodology: Missed Fusion Cases}
\label{sec:taxonomy}

To find missed fusions, we compiled each workload with static and dynamic shapes and compared the generated kernels. Whenever the dynamic compile produced more kernels, we located the check that rejected the fusion and investigated what it was missing. After fixing missed fusions on a case-by-case basis, we were able to organize our changes into the categories in Table~\ref{tab:taxonomy}. Categories~A and~B are general mechanisms. Each covers any fusion that fails for the same reason, not only the workloads that exposed it. The rewrites in Category~C depend on the semantics of individual operations, so we added them one at a time. Category~D relates to miscellaneous bugfixes needed to provide correctness with our other changes.

\begin{table}[t]
\caption{Categories of missed fusion under dynamic shapes.}
\label{tab:taxonomy}
\small
\centering
\setlength{\tabcolsep}{3pt}
\renewcommand{\arraystretch}{1.12}
\begin{tabular*}{\columnwidth}{@{\extracolsep{\fill}}l>{\raggedright\arraybackslash}p{2.95cm}>{\raggedright\arraybackslash}p{2.2cm}l@{}}
\toprule
Type & What blocks fusion & Remedy & Guard cost \\
\midrule
A & Equivalent extents differ in form & Query \texttt{ShapeEnv} & None \\
B & Equality depends on the input & Guard the equality & May recompile \\
C & A redundant operation blocks fusion & Rewrite the operation & None \\
D & Stale facts or invalid indices & Refresh caches or fix indexing & None \\
\bottomrule
\end{tabular*}
\end{table}

\subsection{A: Using Known Shape Facts}
\label{sec:known-facts}
BladeDISC builds a dedicated analysis that tracks which symbolic dimensions are equal, including when one product of dimensions equals another, and uses it to decide what to fuse~\cite{zheng2024bladedisc}. TorchInductor already collects much of this information for a different reason. To emit correct guards, \texttt{ShapeEnv} records what tracing learns about each size symbol: substitutions that express one symbol in terms of others, divisibility facts such as $C \bmod 8 = 0$, and lower and upper bounds. We call the number of elements an operation's loop visits, written as a formula over these symbols, the loop's \emph{extent}. Two operations can share a loop only if their extents are equal. The scheduler did not consult the recorded facts when it compared extents. It only checked whether the two were written as the same formula. Two extents that are always equal but written differently, such as $C$ and $8\lfloor C/8\rfloor$ when eight divides $C$, failed this check, even though \texttt{ShapeEnv} could have proved them equal. Category~A closes this gap without adding guards, so every fusion it enables is legal for all inputs the graph already accepts.

The split-head example in Section~\ref{sec:dynamic-shapes} is one instance. Tracing records that $H$ divides $C$, but the scheduler treated $C$ and $H\lfloor C/H\rfloor$ as different extents. Reshapes cause the same problem with products:
\begin{lstlisting}
# x: [s0, s1]    y: [s2, s3]
z = x.exp()
w = z.reshape(y.shape)
return z, w * y
\end{lstlisting}
Tracing the reshape establishes that both tensors have the same number of elements. \texttt{ShapeEnv} records this by substituting for one of the symbols. The producer's extent is then $s_0 s_1$, while the consumer's can be written as $s_2\lfloor s_0 s_1/s_2\rfloor$. The two are equal for every input the graph accepts, for example 60 for the shapes $(6,10)$ and $(4,15)$. The static compile originally emitted one kernel, while dynamic baseline emitted two.

Similarly, GroupNorm shows that a fact can be recorded in a form the comparison cannot use.
\begin{lstlisting}
# x: [N, C, H, W], C dynamic
out = F.silu(F.group_norm(x, 4, weight, bias))
\end{lstlisting}

GroupNorm splits the $C$ channels into four groups of $q=\lfloor C/4\rfloor$ channels. It computes statistics for each (sample, group) pair and uses them to normalize every element in that group. The normalization of sample $n$, channel $c$ reads row $4n + \lfloor c/q\rfloor$ of the statistics. To fuse the two steps, the scheduler loops over the normalization the same way as the reduction, one statistics row $r$ at a time, so it must recover $n$ and $c$ from each element's position by dividing by $CS$ and $S$, where $S=HW$. Fusion is legal only if the read then simplifies to $r$, and that simplification works only when $C$ is written as $4\lfloor C/4\rfloor$.

\texttt{ShapeEnv} knows that four divides $C$, because GroupNorm checks it. However, \texttt{ShapeEnv} already rewrites $k\lfloor s/k\rfloor$ as $s$ whenever $k$ is known to divide $s$, so that equal expressions share one standard form. This rewrite predates our work. Our change, described in Section~\ref{sec:known-facts-implementation}, writes $C$ as $4\lfloor C/4\rfloor$ for this simplification only and keeps the result only when it removes floor and modulo operations. Inference went from three kernels to two and training from six to five, matching static shapes.

We found the same cause in five components, each of which compared extents by how they were written.
\begin{description}
  \item[A1. Simplification.] The size simplifier ignored divisibility and bounds. For example, it kept $16T\lfloor C/8\rfloor$ rather than $2TC$.
  \item[A2. Matching across reshapes.] Dependency matching and the fusion check rejected equal products written differently.
  \item[A3. Range splitting.] Splitting a loop onto the kernel's iteration groups failed when the factors were written differently.
  \item[A4. FX pattern conditions.] The concatenation, split and linear batching matchers required concrete integer sizes.
  \item[A5. Loop reordering.] A size symbol in a stride, as in $d_0 + s_0 d_1$, was mistaken for a broadcast.
\end{description}

\subsection{B: Guarding Conditional Equalities}
\label{sec:conditional}
Category~B handles equalities that \texttt{ShapeEnv} cannot prove because they do not always hold. Dynamic dimensions of different inputs often receive distinct symbols, even when their sizes match in practice. Consider a reduction of one input feeding a product with another.
\begin{lstlisting}
# x: [s0, s1]    y: [s0, s2]
out = x.amax(-1, keepdim=True) * y
\end{lstlisting}
The row maximum iterates over $s_0 s_1$ elements and the product over $s_0 s_2$. With equal static widths, the reduction and the product share one loop over each row and compile to a single kernel. With dynamic shapes, the fusion is legal only when $s_1=s_2$, which nothing guarantees.

When a fusion is blocked only by such equalities, we guess that they hold and guard on the guess. Inputs that satisfy the guard run the fused graph. An input that fails it triggers one recompilation, which records the negation and produces the unfused graph. Dynamo then keeps both graphs and dispatches each call to the matching one. A wrong guess costs a compilation but never a wrong result.

Our first version matched a single pattern, a reduction followed by elementwise consumers. The current mechanism applies to any pair of nodes that the scheduler would otherwise fuse, including the following.
\begin{lstlisting}
y * x.amax()                    # full reduction
y * x.argmax(-1, keepdim=True)  # index reduction
x / y.sum(-1, keepdim=True)     # other input
x.sum(-1) + y.sum(-1)           # sibling reductions
\end{lstlisting}
In each case the dynamic compile matched the static kernel count, forward and backward, whether the first input had equal or unequal widths. We do not speculate on reductions along the leading axis, on slices, or on fusions that would need more than four equalities.

The scheduler does not fuse external library calls, so it cannot batch independent matrix products. The optional pass that batches linear layers into one batched product needs equal operand shapes for the same reason. We apply the same guard and fallback there, as subtype~B2.

Speculation has two costs. A stream that alternates between equal and unequal widths compiles a second graph. The guard is also chosen from the sizes seen at the first compilation and is not revisited, a limitation we measure in Section~\ref{sec:limits-future}.

\subsection{C: Removing Fusion Barriers}
\label{sec:barriers}
The maximum of a row of identical values equals any entry in that row. In the following example, expansion repeats each row sum across $r$ columns, so taking the maximum recovers the sum whenever $r>0$.
\begin{lstlisting}
a = x.sum(-1)                    # (B, N)
v = a.unsqueeze(-1).expand(-1, -1, r)
out = v.amax(-1).sin()           # (B, N)
\end{lstlisting}
For example, expanding three values across four columns and taking each row's maximum gives
\[
\begin{bmatrix}3\\5\\8\end{bmatrix}
\xrightarrow{\mathrm{expand}}
\begin{bmatrix}3&3&3&3\\5&5&5&5\\8&8&8&8\end{bmatrix}
\xrightarrow{\mathrm{amax}}
\begin{bmatrix}3\\5\\8\end{bmatrix}.
\]
The expanded tensor is a view. In a row starting at offset $p$ with column stride $s$, column $j$ reads offset $p+js$. Expansion sets $s=0$. Every column therefore reads the same element, regardless of the row's width. Once the compiler removes the maximum, it can apply the sine directly to each sum.

In Category~A, a shape constraint makes two schedules compatible. In Category~C, a constraint and the semantics of an operation together justify a rewrite. We identified five patterns.
\begin{description}
  \item[C1. Broadcast axes.] Every position along an axis reads one value. A maximum needs only one read, while a sum must account for the number of repetitions.
  \item[C2. Complete ranges.] A range's length, start, and step determine its values. A search over that range may have a known answer.
  \item[C3. Round trips.] Two transformations may undo one another, or a permutation may leave a subsequent exact sum unchanged.
  \item[C4. Selection before reduction.] If a slice keeps whole rows, we can skip the reductions on discarded rows.
  \item[C5. Integer strength reduction.] A unit contraction dimension turns an integer dot product into a single multiplication. The replacement must preserve overflow behavior.
\end{description}

\subsection{D: Enabling Infrastructure}
\label{sec:infrastructure}
A cached simplification can become stale as tracing discovers new constraints. The following pseudocode illustrates two queries on the same expression.
\begin{lstlisting}
# Illustration of a repeated compiler query
q = C // 4
before = simplify(max(1, q))
# Tracing establishes C % 4 == 0
later = simplify(max(1, q))
\end{lstlisting}
Initially, $C\geq2$ allows $C=2$. In that case $q=0$ and the maximum returns one. Once tracing establishes that four divides $C$, the smallest possible value of $C$ is four. The second query can then return $q$ directly.

Category~D groups three tasks that cut across the other categories. We invalidate cached answers when shape facts change, prepare indices for backend code generation, and measure the effect of each change on the generated program.

\section{Implementation}

\subsection{A: Using Known Shape Facts}
\label{sec:known-facts-implementation}
Most fusion checks compared extents structurally. Others used a helper for products or queried \texttt{ShapeEnv} directly. We consolidated the fusion and tiling comparisons in the \texttt{SizeVarAllocator} method \texttt{statically\_known\_equals}. The method tries three tests in order of increasing cost.
\begin{lstlisting}
def statically_known_equals(self, left, right):
    if left == right:  # the previous behavior
        return True
    left = self.simplify(left)
    right = self.simplify(right)
    if self.statically_known_true(Eq(left, right)):
        return True
    # Try s as k*(s//k) wherever k divides s
    diff = left - right
    forms = self._divisible_symbol_forms(diff)
    return bool(forms) and expand(
        diff.xreplace(forms)) == 0
\end{lstlisting}
The structural test runs first. Every comparison that succeeded before our change still succeeds at the same cost, and the new reasoning runs only where the old check would have rejected the fusion. The second test simplifies both sides with the replacements and divisibility facts that \texttt{ShapeEnv} has recorded and then asks \texttt{ShapeEnv} to prove the equality. We extended the simplifier to cancel a floor division by a known divisor, as in $16T\lfloor C/8\rfloor \to 2TC$, and to drop $\max(1,q)$ when $q\geq1$ is provable. The third test handles the GroupNorm case by rewriting each symbol $s$ with a recorded fact $s \bmod k = 0$ as $k\lfloor s/k\rfloor$. We considered changing the canonical form in \texttt{ShapeEnv} instead, but that would alter every guard and index expression. The rewrite stays local and is accepted only if it proves the equality.

\Needspace{10\baselineskip}
At the call sites, structural comparisons became calls to the helper. For example, the check in \texttt{SIMDScheduling.can\_fuse} for two reductions changed as follows.
\begin{lstlisting}
# Before
ok = numel1 == numel2 and rnumel1 == rnumel2
# After
ok = (sv.statically_known_equals(rnumel1, rnumel2)
      and self._numels_match(numel1, numel2, ...))
\end{lstlisting}
\texttt{\_numels\_match} has its own structural shortcut. A pair accepted only through \texttt{ShapeEnv} must also pass two further checks. Neither node may be a template, and each node's loop ranges must split onto the iteration groups of the combined kernel. The same helper now decides the comparisons in node scheduling, in the reduction width check and in the check for tilings that prevent fusion. The scheduler also checks that a consumer reads a buffer in the order its producer wrote it. Each access is a formula that maps loop counters to a memory offset, such as $s_{94}d_0 + d_1$ for counters $d_0$ and $d_1$ and size symbol $s_{94}$. After a reshape, the same offset can be written $\lfloor s_{27}s_{77}/s_{17}\rfloor d_0 + d_1$. \texttt{ShapeEnv} knows that $s_{94}$ equals this quotient, but it applies a recorded fact only to a whole expression, never to part of one. We therefore compare the two formulas one counter at a time and ask the helper whether the counter's multipliers are equal.

Accepting these fusions exposed code that assumed equal extents are always written the same way. Before generating code, Inductor splits a fused kernel's loop into a few nested loops, called a tiling, and fits each operation's loops into them. One routine divided the kernel's extent by the product of the nested loop sizes, expecting exactly one. When the two were equal but written differently, the quotient did not simplify and the routine crashed. It now checks for equality first. The fitting step also handles two new cases. A leftover loop may be written differently from the nested loop it fills but provably equal to it, and $C$ channels may split into $G$ groups of $\lfloor C/G\rfloor$ channels when $G$ divides $C$. Code generation repeats this fitting for every operation in the final kernel, so each fact used to approve a fusion must also be provable there. Previously, one divisibility fact was not, causing code generation to crash.

We also tried teaching the helper to prove equalities between products of dimensions. Logging every call across our test suites showed that this never changed whether fusion was legal, so we removed it.

For loop reordering (A5), the scheduler may swap an operation's loops so that it walks memory in the same order as the operation it fuses with. It skips broadcast accesses, in which some loop counter does not affect the address. It detected them by requiring the address formula to contain exactly as many symbols as loop counters. With dynamic shapes, the formula $d_0+s_0d_1$ also contains the size symbol $s_0$. The count no longer matched, so the access looked like a broadcast and reordering was refused. The check now asks directly whether every loop counter appears in the formula. Static formulas contain no size symbols, so static compilation is unaffected.

\subsection{B: Guarding Conditional Equalities}
\label{sec:conditional-implementation}
Our first implementation of B was a post-grad FX pass that recognized a reduction followed by elementwise consumers and guarded their trailing widths before lowering. We replaced it with a scheduler step, \texttt{Scheduler.\_fuse\_speculatively}, which runs once after ordinary fusion has finished. Simplified, it reads as follows.
\begin{lstlisting}
best, best_score = None, 0
for n1, n2 in pairs_sharing_a_buffer(nodes):
    eqs = sv.blocking_symbol_equalities(
        extent(n1), extent(n2), max_pairs=4)
    if eqs is None:
        continue
    with sv.assume_equal_symbols(eqs):
        ok = self._can_fuse_impl(n1, n2)
    score = ok and self.score_fusion_memory(n1, n2)
    if score > best_score:
        best, best_score = eqs, score
if best is not None and guard_equal_symbols(best):
    nodes = self.fuse_nodes(nodes)
\end{lstlisting}

\paragraph{Finding blocking equalities}
Candidates are pairs of nodes that read or write a common buffer, the same pairs the scheduler considers for ordinary fusion, up to its usual limit per buffer. For each pair we compare the total extents, including reduction dimensions. \texttt{blocking\_symbol\_equalities} cancels their common factors. Each side of the remaining ratio must be a product of backed symbols, since a guard can only test sizes that Dynamo observes at its inputs. The symbols on the two sides are paired by the input dimension each was traced from. For tensors $x[s_0,s_1,s_2]$ and $y[s_0,s_3,s_4]$ this yields $s_3=s_1$ and $s_4=s_2$. We first paired symbols by name, but names are derived from hashes, and that paired the wrong dimensions. The function rejects a pair that is provably unequal and gives up beyond four equalities. Because each dimension is guarded separately, shapes $(7,4,16)$ and $(7,8,8)$ do not satisfy the guard, even though they have the same number of elements.

\paragraph{Probing legality}
We run the scheduler's full legality check, \texttt{\_can\_fuse\_impl}, under \texttt{assume\_equal\_symbols}. This substitutes the equalities in the simplifier and in \texttt{ShapeEnv} queries without recording a guard. The extent, range splitting, tiling and dependency checks then decide as they would after the guard. These checks compare extents through the Category~A helper, so speculation needed no fusion logic of its own. Three checks in the SIMD backend still compared extents structurally and rejected the fusion even under the assumption, so we routed them through the same helper. A probe can also have side effects. The legality check may reorder a node's loops, and caches may store results that hold only under the assumption. We record loop changes and undo them, swap in fresh simplification caches for the probe, and clear the tiling caches afterward.

\paragraph{Ranking candidates}
Several pairs may be fusable under different equalities. We rank them with \texttt{score\_fusion\_memory}, the estimate the scheduler already uses to order ordinary fusions. It estimates how much memory traffic fusing the two nodes would save, using the sizes of the current inputs. We guard only the highest-scoring candidate. Each guard can add a recompilation, so we add at most one per graph.

\paragraph{Guarding and refusing}
\texttt{guard\_equal\_symbols} asks \texttt{ShapeEnv} to evaluate the conjunction of the equalities on the current inputs, which records a guard either way. If the equalities hold, \texttt{ShapeEnv} replaces each symbol with its partner. The ordinary fusion pass then runs again and sees equal extents, and its cost model still makes the final decision. If they fail, the negation is recorded and the graph stays unfused. When equal widths later arrive, they fail the negated guard, Dynamo recompiles, and the new graph fuses. A stream that mixes equal and unequal widths therefore compiles two graphs, regardless of which arrives first. We do not speculate during ahead-of-time compilation, where there is no guard cache to fall back on, or once the \texttt{ShapeEnv} is frozen. The second case applies when the backward graph is compiled lazily. That graph cannot add guards, but it inherits the replacement installed by the forward graph's guard, so backward fusion follows the forward decision.

\Needspace{8\baselineskip}
\paragraph{Batching linear layers (B2)}
Batching independent matrix products into one batched product remains an FX rewrite, because the scheduler treats external library calls as unfusable. The existing pass groups candidates by their dimensions. These are now canonicalized with \texttt{ShapeEnv}, so dimensions that are already known to be equal share a group (A4). If enabled, a second round considers the remaining groups and guards one conjunction stating that all operand shapes in a group are equal. The conjunction also includes a bound on the group's working set, so inputs that are too large fail the guard and run unbatched. The round is limited to one guard per graph, eight products and 32 conditions, and it uses the same rules as the scheduler for deciding when guards are allowed.

\subsection{C: Removing Fusion Barriers}
\label{sec:barrier-implementation}
The five examples below target Apple GPUs through the Metal Performance Shaders (MPS) backend. We match operations in the FX graph or simplify them during lowering. Each rule checks the required shape, data type, and layout. The original operation remains in place if any check fails. Some rules also apply to static shapes.

\Needspace{12\baselineskip}
\paragraph{C1. Reading a repeated value once}
For the FP32 maximum in Section~\ref{sec:barriers}, the lowering checks that the input is a view with a single reduced axis of stride zero. It must also prove the axis is nonempty, since an empty maximum must raise an error. We set the reduction extent to one and reuse the single-element lowering. With the sine as the sole consumer, this gives
\begin{lstlisting}
out = x.sum(-1).sin()
\end{lstlisting}
The example went from two generated Metal kernels to one. If the program returns the maximum itself, the lowered operation still produces a separate result buffer.

\paragraph{C2. Computing insertion positions directly}
The left insertion index of $i$ is the number of entries smaller than $i$. In the range from zero through six, only zero and one precede two. The index is therefore two. The same argument gives index $i$ for every query in a zero-based, unit-step range covered by the boundaries.
\begin{lstlisting}
n, c = x.size(1), ref.size(0)
torch._check(n <= c)
torch._check(c <= 128)
opts = dict(device=x.device, dtype=torch.int32)
q = torch.arange(n, **opts)
b = torch.arange(c, **opts)
i = torch.searchsorted(b, q)
out = (x.sum(-1) + i).sin()

# After rewriting the search
out = (x.sum(-1) + q.to(torch.int64)).sin()
\end{lstlisting}
The example bounds the range length at 128. The matcher accepts larger ranges if it can prove coverage, a boundary length within the int32 limit, and a unit-stride result. The cast preserves the int64 index type. Right insertion would place $2$ at index $3$, so the rule excludes it. The rewrite removed the external search and reduced three generated Metal launches to one.

\Needspace{13\baselineskip}
\paragraph{C3. Reconstructing an image from tiles}
A $4\times4$ image splits into four disjoint $2\times2$ tiles at stride two. Folding the tiles back adds exactly one contribution per pixel. This holds for even spatial sizes $H,W\geq2$. Here \texttt{F} denotes \texttt{torch.nn.functional}.
\begin{lstlisting}
tiles = F.unfold(a, kernel_size=2, stride=2)
out = F.fold(tiles, (H, W),
             kernel_size=2, stride=2)

# Preserve the sign of zero and the gradient
out = torch.where(a == 0, a - a.detach(), a)
\end{lstlisting}
A direct copy would preserve negative zero. Fold starts each accumulator at positive zero, so a lone negative zero contributes positive zero. Subtracting the detached value at zero reproduces that sign. Only the first operand contributes to the gradient, so the derivative remains one. The pre-grad pass requires adjacent operations, one use of the tiles, and matching contiguous four-dimensional FP32 tensors with a positive channel count. Overlapping tiles retain the original fold.

\paragraph{C4. Selecting rows before summing them}
For an input of shape $(2,100,64)$, summing the last dimension computes 200 sums. With $s=10$ and $e=20$, the slice retains ten sums per batch. Moving the slice earlier eliminates 180 sums while preserving all 64 inputs to each retained sum.
\begin{lstlisting}
out = x.sum(-1)[:, s:e].sin() + y

# Select complete rows first
out = x[:, s:e, :].sum(-1).sin() + y
\end{lstlisting}
For an FP32 input of shape $(B,N,K)$, the number of sums falls from $BN$ to $B(e-s)$. The matcher requires $0\leq s<e\leq N$, unit step, and a single use of the sum. It checks that $B(e-s)K$ fits in a signed 32-bit index and rejects consumers that could observe the layout change.

The rewrite is legal even for a wide slice. On the Apple M5, however, it slowed execution when the slice kept half or nearly all of the rows. We therefore require $8(e-s)\leq N$. This cutoff reflects the workloads we tested.

Moving a crop before LayerNorm requires a further check. A discarded row containing a NaN can receive NaN gradients even with zero upstream gradient. Cropping first would give it zero gradients. Our rule handles an unweighted LayerNorm over the last dimension followed by a crop and sine. We apply it only when gradients are disabled for the input.

\paragraph{C5. Replacing a one-term dot product}
For an $(M,1)$ column and a $(1,N)$ row, each output entry is $C_{ij}=A_{i0}B_{0j}$. Broadcasting computes all $MN$ products directly.
\begin{lstlisting}
out = ((a * 3) @ b) + 5

# Broadcast the int32 column and row
out = ((a * 3) * b) + 5
\end{lstlisting}
Unsigned multiplication followed by a signed reinterpretation of the low 32 bits preserves int32 wraparound. We require contiguous output, signed 32-bit dimension bounds, and $MN\leq16{,}384$. At $520\times786$, the rewrite reached only $0.61\times$ native queued throughput. On smaller inputs, one kernel replaced two generated kernels and an external matrix multiplication.

\Needspace{16\baselineskip}
\subsection{D: Enabling Infrastructure}
\label{sec:support-implementation}
\paragraph{D1. Invalidating cached simplifications}
The range and loop simplification caches use a key from \texttt{ShapeEnv} that tracks, among other things, the number of divisibility facts and changes to symbol bounds. A change in the key invalidates the cached results.
\begin{lstlisting}
version = self.shape_env._get_key()
if version != shape_version:
    cache.clear()
    shape_version = version
\end{lstlisting}
Our regression test repeats the lookup after adding the divisibility fact. It checks both the simplified expression and whether three loops with extents $8$, $4$, and $\lfloor C/4\rfloor$ merge into a single loop of extent $8C$.

\Needspace{25\baselineskip}\paragraph{D2. Emitting indices for Metal bounds checks}
In our test, each row has 96 values and the template has length eight. After softmax, the following code partitions each row into twelve disjoint windows.
\begin{lstlisting}
w = template.size(0)
torch._check(x.size(-1) % w == 0)
out = x.softmax(-1).unfold(-1, w, w).sin()
\end{lstlisting}
The forward pass compiled, but the backward pass failed to compile. A scatter operation used an undeclared loop index in its bounds check. The associated load used a different expression, so generating the load never declared the missing index.

We now prepare the checked index and its extent before converting them to Metal source. This emits the required loop variables while keeping bounds checks enabled.
\begin{lstlisting}
expr_str = self.index_to_str(
    self.prepare_indexing(expr))
size_str = self.index_to_str(
    self.prepare_indexing(size))
\end{lstlisting}
We verified the repair independently of window fusion by comparing forward values and input gradients with eager PyTorch.

\paragraph{D3. Checking correctness and performance}
We compared compiled outputs with eager PyTorch across shapes and layouts. We also checked graph reuse, strides, storage sharing, and gradients where applicable. In the original XSA reproduction, we compared FP32 gradients with eager execution. BF16 gradients already differed from eager before our changes, so we checked them against the unoptimized dynamic compiler. Negative controls tested when a rewrite should be rejected. For instance, C2 retains the search when the query range exceeds the boundary range.

We distinguished kernel definitions from calls in the generated wrapper. In C2, the baseline called one range kernel twice. We timed compilation separately, then measured latency by synchronizing after each call and throughput by synchronizing after a block of queued calls. We rejected a candidate that simplified a modular index and removed one kernel but reduced queued throughput on small inputs.

\section{Results}
\label{sec:results}

We used two complementary experiments. On the Apple M5, we counted kernels for XSA and isolated individual Metal rewrites. In a separate study on the Apple M2, NVIDIA A40 and NVIDIA RTX PRO 6000 Blackwell, we compared the \href{https://github.com/Joshveer/pytorch/tree/c79633996ebc2114482ae5a4ff3cb409d79a8a9c}{baseline compiler} with the \href{https://github.com/Joshveer/pytorch/tree/b5a0aeebc6284e63579752d702f4938a17b15e3e}{optimized compiler} on 23 workloads, each compiled with static and dynamic shapes. We held the native runtime fixed within each device. On the Apple M2 we loaded the changed Python modules over the November 15 PyTorch nightly. On Great Lakes we built PyTorch separately for each NVIDIA GPU with CUDA 12.8.

We report speedup as baseline time divided by optimized time on the same GPU. For the three-device study, we timed blocks of 12 calls after warmup, synchronizing at block boundaries. On CUDA we ran each revision twice, reversing their order on the second pass, and took the median over 22 blocks per revision. On the M2 we alternated revisions and took the median of 12 paired ratios. All forward checks in this suite passed. Both revisions differed from eager PyTorch on BF16 XSA gradients on all three devices, so we report FP32 training times.

\subsection{Metal Results}
\paragraph{Apple M5: XSA projection}
Our FP32 reproduction started from seven generated kernels for \texttt{unsqueeze} and four for \texttt{expand}. The upstream report used a different compiler revision and reported eight and four, respectively. After the fix, the dynamic and static counts matched on Metal. The \texttt{unsqueeze} variant used two forward and four backward kernels, and \texttt{expand} used one forward and two backward kernels.

\paragraph{Apple M5: Category C}
All 26 rewrites in Appendix~\ref{sec:cases-c} reduced the number of generated Metal launches on their respective inference workloads. The latency gains varied with the operation and input size. Reconstructing disjoint tiles yielded speedups of $1.14\times$ to $9.17\times$. Pixel shuffle followed by its inverse ranged from $0.99\times$ to $1.03\times$.

We checked the \href{https://github.com/Joshveer/pytorch/tree/7d193ca6f3674aff0998f52a8c4efa49d5daa12f}{final compiler implementation} against the optimized launch counts in the appendix. All 63 combinations of workload and input shape matched. The timing ranges come from earlier experiments that isolated each rewrite.

\paragraph{Apple M2: Which dimension varies?}
On the M2, we held the timed input at \(2\times512\times512\) and varied which axes were symbolic. Each workload normalized the last axis, split it into eight heads and applied a pointwise operation. With only sequence length symbolic, both compilers generated one kernel. Speedups ranged from \(1.00\times\) to \(1.10\times\). With only the hidden width symbolic, the baseline generated two kernels and our compiler generated one. Across 16 alternating pairs, median speedups were \(7.56\times\) for softmax, \(5.82\times\) for LayerNorm and \(6.00\times\) for RMSNorm.

In the main sweep, increasing both sequence length and hidden width to 2048 gave M2 speedups of \(10.55\times\) for softmax, \(10.60\times\) for LayerNorm and \(7.57\times\) for RMSNorm. The softmax control at \(2\times512\times512\) omitted the head split and ran at \(0.99\times\) baseline throughput.

\subsection{CUDA Results}
Appendix~\ref{sec:cuda-benchmarks} reports warm execution times and first-call costs for all 23 workloads on both GPUs.
\begin{table}[ht]
\caption{Warm FP32 speedup for dynamic shapes on Great Lakes. Medium and large split-head inputs have shapes \(2\times512\times512\) and \(2\times2048\times2048\), respectively. The control uses the medium shape. The row maximum reduces a \(1024\times256\) input and scales a second tensor of width \(W\).}
\label{tab:cuda-fusion-results}
\centering
\small
\begin{tabular*}{\columnwidth}{@{\extracolsep{\fill}}lrr@{}}
\toprule
Workload & A40 & RTX PRO 6000 \\
\midrule
Softmax, no split & 1.00\(\times\) & 0.99\(\times\) \\
Softmax, medium & 1.23\(\times\) & 1.30\(\times\) \\
LayerNorm, medium & 1.24\(\times\) & 1.26\(\times\) \\
RMSNorm, medium & 1.17\(\times\) & 1.21\(\times\) \\
\midrule
Softmax, large & 1.04\(\times\) & \textbf{2.23\(\times\)} \\
LayerNorm, large & 1.07\(\times\) & \textbf{2.09\(\times\)} \\
RMSNorm, large & 0.98\(\times\) & \textbf{2.32\(\times\)} \\
\midrule
Row maximum, \(W=256\) & 1.16\(\times\) & 1.20\(\times\) \\
Row maximum, \(W=192\) & 0.98\(\times\) & 0.98\(\times\) \\
Guarded linear batching & 1.40\(\times\) & 1.60\(\times\) \\
\bottomrule
\end{tabular*}
\end{table}

\paragraph{Split-head workloads}
At the medium size, all three split-head workloads ran faster on both GPUs (Table~\ref{tab:cuda-fusion-results}). Speedups ranged from \(1.17\times\) to \(1.24\times\) on the A40 and from \(1.21\times\) to \(1.30\times\) on Blackwell. The no-split control stayed within 1\% of baseline on both devices.

At the large size, Blackwell throughput more than doubled for all three operations. RMSNorm fell from \(45.9\) to \(19.8\,\mu\mathrm{s}\) per call and softmax from \(52.2\) to \(23.4\,\mu\mathrm{s}\). Both gains held across the two passes. LayerNorm varied from \(1.72\times\) to \(2.45\times\). On the A40, the large workloads ranged from \(0.98\times\) to \(1.07\times\) in the main sweep.

\paragraph{Conditional fusion and batching}
When the widths matched, guarding the row maximum and its consumer yielded \(1.16\times\) on the A40 and \(1.20\times\) on Blackwell. Unequal widths remained legal and took about 2\% longer than baseline. The optional batching pass grouped five linear maps sharing one input. This reduced time from \(152\) to \(109\,\mu\mathrm{s}\) on the A40 and from \(50.7\) to \(31.6\,\mu\mathrm{s}\) on Blackwell.

\paragraph{XSA training}
On the A40, forward and backward together sped up by \(1.06\times\) for \texttt{unsqueeze} and \(1.04\times\) for \texttt{expand}. On Blackwell, both variants ran faster in one pass and slower in the other, so we could not establish a consistent gain.

\subsection{Cross-Architecture Analysis}
The same split-head transformation had different effects across devices. For large softmax, the M2 achieved \(10.55\times\), Blackwell \(2.23\times\) and the A40 \(1.04\times\). To understand the CUDA difference, we compared dynamic execution with the static baseline on each GPU.

On Blackwell, making the shape dynamic raised the baseline time from \(14.9\) to \(52.2\,\mu\mathrm{s}\). Our changes brought it down to \(23.4\,\mu\mathrm{s}\), recovering 77\% of the extra time. On the A40, the corresponding times were \(128.6\), \(237.2\) and \(229.1\,\mu\mathrm{s}\), recovering about 7.5\%. Thus the A40 had the larger absolute penalty, but our changes removed less of it.

When we compiled large softmax first on the A40, we measured \(1.49\times\), compared with \(1.04\times\) after compiling smaller shapes. The runs also differed in compilation history, so these measurements cannot isolate the contribution of GPU architecture.

\Needspace{6\baselineskip}
\section{Limitations and Future Work}
\label{sec:limits-future}

Our taxonomy identifies when fusion is legal, but its benefit can change as input shapes vary. When two reductions competed for fusion on the M2, the scheduler chose the larger one. Swapping their sizes preserved both width equalities, so the graph retained its original choice and time rose from \(45\) to about \(151\,\mu\mathrm{s}\). Revisiting that choice incurs its own cost. In a separate A40 workload, matching widths saved \(7.3\,\mu\mathrm{s}\) per call, but the first width mismatch triggered recompilation and took 541--628\,ms. Future work should evaluate guard selection over realistic sequences of input shapes, including the cost of compiling additional graphs.

The benefits also depend on which dimensions vary. In two randomly initialized, two-layer causal decoders with and without XSA, we varied sequence length from 64 to 256 tokens while holding hidden width at 256. Both compilers reused one graph, and warm inference speedups ranged from \(0.998\times\) to \(1.010\times\) on the M2 and A40. Measuring how often each category occurs in larger training and inference workloads would help identify which rewrites warrant further development and testing beyond Metal and CUDA.

\section{Conclusion}

TorchInductor often emits more kernels under dynamic shapes than under static shapes, and in most cases we studied the compiler was failing to use information it already collected. To fix this, we made fusion decisions consult \texttt{ShapeEnv} facts consistently (Category~A),  added a scheduler step that speculates on unknown symbol equalities with a guard and an unfused fallback (Category~B), and extended matmul batching to symbolic shapes.
On CUDA, these changes matched static-shape kernel counts on our reproductions, with speedups up to about $1.4\times$ on the A40 and $2.32\times$ on the RTX PRO 6000.
We also organized every fix into a four-category taxonomy: known facts unused, speculation on unknown facts, shape-proven barrier removal, and enabling infrastructure. Our results demonstrate that existing symbolic shape information can recover missed fusion opportunities in dynamic-shape ML workloads, although the resulting performance gains depend on the workload, hardware, and dimensions that vary.

\flushcolsend
\bibliographystyle{ACM-Reference-Format}
\bibliography{fusion-references}

\onecolumn
\appendix
\section{Category C benchmarks on Metal}
\label{sec:cases-c}
We benchmarked one inference workload for each of the 26 Category~C rewrites on an Apple M5. The rows follow the \href{https://github.com/Joshveer/pytorch/blob/7d193ca6f3674aff0998f52a8c4efa49d5daa12f/tools/inductor/missed_fusion_taxonomy.md}{project taxonomy}. Each workload name links to its implementation.

\begin{table}[h]
\caption{Generated Metal launches, synchronized speedup, and change in compilation time for each rewrite.}
\label{tab:category-c-metal}
\centering
\small
\setlength{\tabcolsep}{4pt}
\renewcommand{\arraystretch}{1.16}
\begin{tabular*}{\linewidth}{@{\extracolsep{\fill}}llrrr@{}}
\toprule
Type & Workload & Launches & Speedup ($\times$) & Compile $\Delta$ (ms) \\
\midrule
C1 & \href{https://github.com/Joshveer/pytorch/commit/94806f7d8126297255b669782185d6539c7c8340}{Broadcast extrema} & $2\to1$ & 1.01--1.18 & $-4.9$ to $-4.0$ \\
C1 & \href{https://github.com/Joshveer/pytorch/commit/e274377287a22c7efc3d7017c6b44ac61d2e367d}{Bounded int32 broadcast sum} & $2\to1$ & 1.03--1.16 & $-4.1$ to $-2.2$ \\
C1 & \href{https://github.com/Joshveer/pytorch/commit/e7c913f14157f04db17160cb50d55722d62e250c}{Population variance} & $2\to1$ & 1.45--2.24 & $-7.3$ to $-5.0$ \\
C1 & \href{https://github.com/Joshveer/pytorch/commit/315360f8bb305451e464b4a73df9907e28a5e03d}{Last broadcast cummax value} & $2\to1$ & 1.69--2.63 & $-4.3$ to $-3.6$ \\
\addlinespace[3pt]
C2 & \href{https://github.com/Joshveer/pytorch/commit/f773f2a515f271baf06fee74034cf245f6cbf90c}{Uniform range mask} & $2\to1$ & 1.43--2.88 & $-8.7$ to $-6.9$ \\
C2 & \href{https://github.com/Joshveer/pytorch/commit/7a06a39363c5c1d8a0b1a89a03f6ad8f642dc891}{Complete masked scatter} & $3\to1$ & 1.38--1.89 & $-8.7$ to $-8.1$ \\
C2 & \href{https://github.com/Joshveer/pytorch/commit/0db14dc177a45dd8d71e1eb0459f3fc273b0e3e7}{Flattened nonzero indices} & $3\to1$ & 1.35--1.88 & $-9.2$ to $-8.0$ \\
C2 & \href{https://github.com/Joshveer/pytorch/commit/9257b578bdf6c258d3760e2eaabde59f0839e8a3}{One-hot row counts} & $2\to1$ & 1.33--2.36 & $-10.7$ to $-8.9$ \\
C2 & \href{https://github.com/Joshveer/pytorch/commit/77d9367e47a50dc5c86f7c7710a65e00417a0f44}{Complete histogram} & $2\to1$ & 2.07--2.73 & $-10.7$ to $-7.1$ \\
C2 & \href{https://github.com/Joshveer/pytorch/commit/dea6c97ab67aa7978d3eb32f807dbad7ae7a3536}{Left insertion indices} & $3\to1$ & 1.01--1.09 & $-6.8$ to $-5.2$ \\
C2 & \href{https://github.com/Joshveer/pytorch/commit/96bc8e77708d3eb5b075e756928d5a252415782b}{Ascending sort values} & $2\to1$ & 1.01--1.03 & $-3.4$ to $-3.0$ \\
C2 & \href{https://github.com/Joshveer/pytorch/commit/72fcec2557f7df5fd4c1da2b91b30c4fd4660d90}{Singleton sum bags} & $4\to2$ & 1.00--1.06 & $-7.5$ to $-6.7$ \\
C2 & \href{https://github.com/Joshveer/pytorch/commit/9a3636321f3681218ca7cf9f24255137ce3fed20}{Right identity matmul} & $3\to1$ & 1.22--3.03 & $-21.5$ to $-10.9$ \\
C2 & \href{https://github.com/Joshveer/pytorch/commit/08703cad9943c9311e444c0d0f2d90b2042940f2}{Same-size nearest copy} & $2\to1$ & 1.01--1.02 & $-15.9$ to $-14.6$ \\
\addlinespace[3pt]
C3 & \href{https://github.com/Joshveer/pytorch/commit/06a9972bf68de2fd35fb12d8324c8e3227dc2784}{Pixel shuffle round trip} & $2\to1$ & 0.99--1.03 & $-565.6$ to $-538.5$ \\
C3 & \href{https://github.com/Joshveer/pytorch/commit/83eeae34642c2d5c278ffd53040e95328f8513eb}{Nonoverlapping image tiles} & $3\to1$ & 1.14--9.17 & $-72.6$ to $-71.8$ \\
C3 & \href{https://github.com/Joshveer/pytorch/commit/efeee49fefcd3c1094c5bd7b645d8e3e7cd22f70}{Differences of int32 prefix sums} & $2\to1$ & 1.93--5.99 & $-33.8$ to $-32.9$ \\
C3 & \href{https://github.com/Joshveer/pytorch/commit/b0acfcb8a48a4d7ece5079b6d66029d781fac7f6}{Sum of full-width top-k} & $2\to1$ & 1.05--1.65 & $-7.5$ to $-6.6$ \\
\addlinespace[3pt]
C4 & \href{https://github.com/Joshveer/pytorch/commit/730563f66a24c5612f0648f651de68239037c2b1}{Crop before LayerNorm} & $2\to1$ & 1.10--1.46 & $+10.7$ to $+11.2$ \\
C4 & \href{https://github.com/Joshveer/pytorch/commit/4cce3c603924358afd4f10e9bc2a323cd0eacaf3}{Narrow rectangular crop} & $2\to1$ & 1.04--1.78 & $-1.6$ to $+0.2$ \\
C4 & \href{https://github.com/Joshveer/pytorch/commit/feed25f7e8db4641ed96823483ff51c0bb4cd3ce}{Main diagonal before sum} & $2\to1$ & 1.00--1.80 & $-2.9$ to $-1.7$ \\
C4 & \href{https://github.com/Joshveer/pytorch/commit/24ac42a1c7103549993b16b332984faa03fb8b76}{Grouped int32 maxima} & $2\to1$ & 0.98--1.10 & $-11.4$ to $-7.6$ \\
\addlinespace[3pt]
C5 & \href{https://github.com/Joshveer/pytorch/commit/39ec6aa781643d1901b3f9fd990b4eb5f1add20a}{Single-term int32 matmul} & $2\to1$ & 0.95--1.02 & $-1.2$ to $+3.1$ \\
C5 & \href{https://github.com/Joshveer/pytorch/commit/76296f6a56383c2427ea3d9349bc66ccea3f7285}{Shared matmul, computed inputs} & $3\to2$ & 1.01--1.14 & $-8.7$ to $-7.5$ \\
C5 & \href{https://github.com/Joshveer/pytorch/commit/a15547027fb79f866ec7e30bf2e9b4a33e485138}{Regular int32 segment sums} & $3\to1$ & 1.01--1.18 & $-8.3$ to $-7.8$ \\
C5 & \href{https://github.com/Joshveer/pytorch/commit/071e83a51cd299966959e46104dbe56285fc9040}{Final int32 prefix} & $2\to1$ & 1.15--2.91 & $-7.2$ to $-6.8$ \\
\bottomrule
\end{tabular*}
\end{table}

\noindent\textbf{How to read the table.}
The arrow gives the number of generated Metal launch sites in the wrapper before and after the rewrite. Two calls to the same kernel count twice. External calls, such as matrix multiplication and search, contribute to latency but are excluded from the launch count. We synchronized after each call. Speedup is baseline latency divided by optimized latency, so values below one indicate a slowdown.

\noindent\textbf{Scope.}
For each workload, we disabled the rule or restored the earlier compiler logic to obtain a baseline. Each range spans the paired medians across input sizes and runs. Compile $\Delta$ is the difference in uncached Dynamo \texttt{compile\_inner} time (optimized minus baseline). Negative values indicate savings. We measured the rules at different revisions, so the speedups cannot be combined into a model-level estimate.

\noindent\textbf{Workload details.}
Moving the crop before LayerNorm saved one launch and reduced latency, but added about 11\,ms to compilation. For singleton embedding bags, we kept the reduction separate because full fusion reduced queued throughput. The broadcast extrema row measures the maximum. The shared matrix products use computed right operands.

\clearpage
\section{Dynamic-shape benchmarks on CUDA}
\label{sec:cuda-benchmarks}
We ran the same 23 workloads on an NVIDIA A40 and an NVIDIA RTX PRO 6000 Blackwell on Great Lakes. Table~\ref{tab:cuda-complete} compares the baseline and optimized compilers on each device. The largest Blackwell gains came from splitting a normalized tensor into attention heads. On the A40, the medium inputs benefited more than the large inputs for all three normalization operations.

\begin{table}[h]
\caption{Dynamic-shape execution times and first-call costs on CUDA. Base and Opt. are median warm times per call in microseconds. Speedup is the ratio of unrounded baseline to optimized time. $\Delta$ is optimized minus baseline first-call time in milliseconds.}
\label{tab:cuda-complete}
\centering
\small
\setlength{\tabcolsep}{4pt}
\renewcommand{\arraystretch}{1.16}
\begin{tabular*}{\linewidth}{@{\extracolsep{\fill}}lrrrrrrrr@{}}
\toprule
& \multicolumn{4}{c}{NVIDIA A40} & \multicolumn{4}{c}{RTX PRO 6000 Blackwell} \\
\cmidrule(lr){2-5}\cmidrule(lr){6-9}
Workload & Base & Opt. & Speedup ($\times$) & $\Delta$ (ms) & Base & Opt. & Speedup ($\times$) & $\Delta$ (ms) \\
\midrule
Softmax, no split (M) & 48.8 & 48.9 & 1.00 & $-74$ & 13.4 & 13.5 & 0.99 & $+4$ \\
\midrule
Softmax (S) & 64.2 & 52.6 & 1.22 & $-4519$ & 18.7 & 14.7 & 1.27 & $-1318$ \\
Softmax (M) & 64.9 & 52.8 & 1.23 & $-8$ & 19.1 & 14.6 & 1.30 & $-2$ \\
Softmax (L) & 237.2 & 229.1 & 1.04 & $-3$ & 52.2 & 23.4 & \textbf{2.23} & $-1$ \\
\midrule
LayerNorm (S) & 64.6 & 52.8 & 1.22 & $-279$ & 18.8 & 14.7 & 1.28 & $-183$ \\
LayerNorm (M) & 65.8 & 53.1 & 1.24 & $-5$ & 19.0 & 15.0 & 1.26 & $0$ \\
LayerNorm (L) & 189.1 & 176.9 & 1.07 & $-5$ & 40.4 & 19.3 & \textbf{2.09} & $-1$ \\
\midrule
RMSNorm (S) & 65.6 & 56.7 & 1.16 & $-109$ & 19.2 & 16.0 & 1.20 & $-139$ \\
RMSNorm (M) & 66.5 & 57.0 & 1.17 & $+3$ & 19.7 & 16.2 & 1.21 & $-14$ \\
RMSNorm (L) & 186.6 & 190.1 & 0.98 & $-3$ & 45.9 & 19.8 & \textbf{2.32} & $-1$ \\
\midrule
GroupNorm + SiLU & 348.0 & 338.9 & 1.03 & $-112$ & 128.9 & 160.9 & 0.80 & $-826$ \\
Maximum + reshape & 73.2 & 65.0 & 1.13 & $+111$ & 22.0 & 19.7 & 1.12 & $-35$ \\
\midrule
Row max, equal & 55.8 & 48.0 & 1.16 & $-26$ & 16.2 & 13.5 & 1.20 & $-90$ \\
Row max, unequal & 55.5 & 56.5 & 0.98 & $+333$ & 16.1 & 16.5 & 0.98 & $+242$ \\
Row statistics & 61.2 & 53.9 & 1.14 & $-106$ & 17.5 & 15.3 & 1.15 & $-63$ \\
Products, large first & 82.6 & 75.7 & 1.09 & $+13$ & 26.8 & 23.8 & 1.13 & $-53$ \\
Products, large second & 82.5 & 74.6 & 1.11 & $+43$ & 27.1 & 23.9 & 1.13 & $+1$ \\
\midrule
Linear batching & 152.0 & 108.8 & 1.40 & $+1137$ & 50.7 & 31.6 & 1.60 & $+405$ \\
Broadcast scan & 63.7 & 63.8 & 1.00 & $-99$ & 20.0 & 20.2 & 0.99 & $-279$ \\
\midrule
XSA unsqueeze, FP32 & 412.9 & 390.4 & 1.06 & $+13$ & 156.9 & 182.3 & 0.86 & $+356$ \\
XSA expand, FP32 & 363.8 & 349.6 & 1.04 & $-397$ & 100.8 & 137.4 & 0.73 & $-103$ \\
\midrule
XSA unsqueeze, BF16 & 397.5 & 378.1 & --- & $-118$ & 154.8 & 145.3 & --- & $+4$ \\
XSA expand, BF16 & 357.0 & 337.3 & --- & $-25$ & 102.6 & 136.9 & --- & $+9$ \\
\bottomrule
\end{tabular*}
\end{table}

\noindent\textbf{Input sizes.}
Small (S), medium (M) and large (L) denote $2\times32\times128$, $2\times512\times512$ and $2\times2048\times2048$, respectively. All three normalization workloads split the final dimension into eight heads. The no-split softmax control uses the medium shape. GroupNorm uses four groups on a $4\times64\times32\times32$ input. The reshape maps the row maxima of a $40\times84\times256$ tensor to $5\times8\times12\times7$ before addition.

\noindent\textbf{Conditional fusion.}
The row maximum reduces a $1024\times256$ input and scales a second tensor with 256 or 192 columns. The statistics row times matching $4096\times512$ inputs before the width change discussed in Section~\ref{sec:limits-future}. The product rows swap the order of $1024\times257$ and $23\times48$ inputs. Linear batching uses five weight matrices and a shared input, each $128\times128$.

\noindent\textbf{Timing and correctness.}
We took the median of 22 warm blocks per revision, reversing compiler order in the second pass. First-call times include compilation and execution. Each $\Delta$ compares two observations per revision and can depend on earlier compilations in the same process. Small softmax ran first. GroupNorm and XSA include forward and backward execution. XSA uses 2,048 tokens, 32 query heads, four key/value heads and head dimension 64. Both Blackwell FP32 XSA speedups crossed $1\times$ between passes. Dashes mark BF16 cases where both revisions disagreed with eager gradients.

\end{document}